\documentclass[10pt,twocolumn,letterpaper]{article}

\usepackage[pagenumbers]{cvpr} 
\usepackage{bibunits}
\definecolor{cvprblue}{rgb}{0.21,0.49,0.74}
\usepackage[pagebackref,breaklinks,colorlinks,allcolors=cvprblue]{hyperref}

\makeatletter

\patchcmd{\@startbibunit}
  {\endlinechar-1}
  {\endlinechar-1\makeatletter}
  {}
  {\PackageWarning{bibunits}{Failed to patch startbibunit}}

\patchcmd{\@finishstartedbibunit}
  {\endlinechar-1}
  {\endlinechar-1\makeatletter}
  {}
  {\PackageWarning{bibunits}{Failed to patch finishbibunit}}

\makeatother

\def\confName{CVPR}
\def\confYear{2027}

\title{PGGR-Splat: Differentiable Polarization Guidance for Feed-Forward Gaussian Geometry Refinement}

\author{
Rongjia Yu \qquad
Tong Jia \qquad
Yizhe Liu \qquad
Kunyang Wu\\
Northeastern University, China\\
}

\begin{document}
\maketitle
\begin{abstract}
Feed-forward Gaussian Splatting enables efficient 3D reconstruction from sparse RGB views, yet plausible renderings may conceal geometric inaccuracies, particularly on reflective and textureless surfaces. Polarization provides complementary geometric cues, but existing polarization-guided methods rely on costly per-scene optimization, while large-scale polarimetric training data remain scarce. To address these limitations, we propose PGGR-Splat, a polarization-guided test-time geometry refinement framework that preserves pretrained RGB backbones without updating their weights. Exploiting the differentiable Gaussian–normal–polarization mapping, our two-stage strategy first optimizes RGB input perturbations by backpropagating polarization gradients through the frozen backbone, then directly refines Gaussian centers and orientations using a shared 3D displacement field and bounded rotation updates. Experiments on three datasets covering synthetic and real-world scenes demonstrate more accurate surface reconstruction than representative RGB feed-forward methods, with substantially shorter reconstruction times than conventional per-scene polarization-guided approaches.
\end{abstract}    
\begin{figure*}
  \centering
  \includegraphics[width=\linewidth]{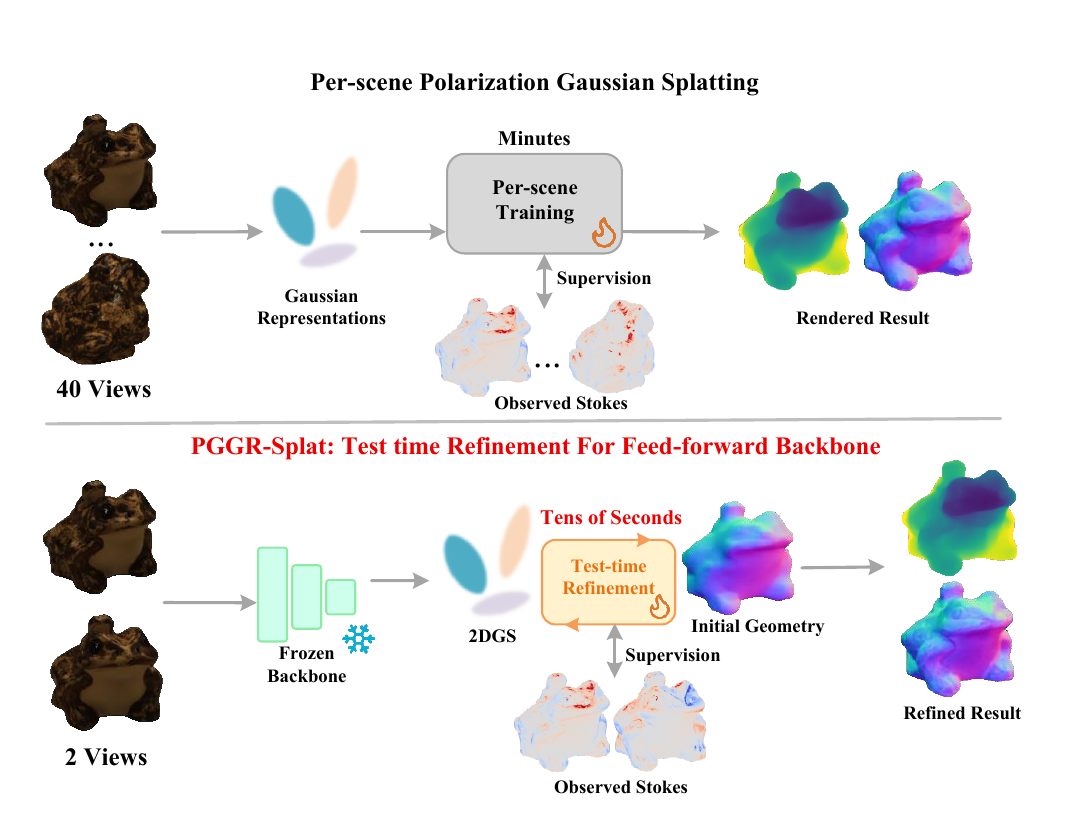}
\caption{Comparison between conventional polarization-guided Gaussian Splatting and PGGR-Splat. Conventional methods rely on per-scene optimization using dense multi-view polarization observations, resulting in high computational costs. In contrast, PGGR-Splat initializes the scene from only two RGB views using a frozen feed-forward backbone and refines its geometry through polarization-guided test-time optimization. Compared with per-scene optimization, PGGR-Splat enables more efficient polarization-guided geometry refinement while improving surface reconstruction quality.}
\label{fig:1}
\end{figure*}

\section{Introduction}
\label{sec:intro}
Three-dimensional reconstruction is fundamental to robotic manipulation, virtual reality, and scene understanding. Recently, 3D Gaussian Splatting\cite{kerbl20233d} has demonstrated remarkable efficiency and rendering quality. Building upon this representation, RGB-based feed-forward Gaussian Splatting methods \cite{chen2024mvsplat}\cite{xu2024depthsplat} enable scene reconstruction from sparse input views without expensive per-scene optimization. However, despite their impressive novel-view synthesis performance, these methods often suffer from appearance–geometry ambiguities, where visually plausible renderings may conceal inaccurate depths, Gaussian positions, and surface orientations. Although recent methods like \cite{hosseinzadeh2025g3splat} have introduced geometric priors to alleviate these issues, recovering reliable geometry remains challenging in reflective, transparent, and textureless regions.

Polarization imaging provides complementary physical cues related to surface orientation and light–material interactions, offering additional constraints beyond RGB appearance. Recent polarization-guided Gaussian Splatting methods \cite{guo2026polargs}\cite{han2025polgs}\cite{shan2026polarguide}\cite{wu2026phygap} have demonstrated promising reconstruction performance, particularly on challenging surfaces. However, these methods generally rely on computationally expensive per-scene optimization, as illustrated in
Fig.~\ref{fig:1}. Extending polarization guidance to feed-forward reconstruction is also nontrivial, primarily due to the scarcity of large-scale polarimetric datasets required for network training.

An alternative is to introduce polarization guidance at test time. Inspired by Poppy \cite{kim2026poppy}, which refines monocular normal prediction through differentiable polarization rendering, we explore the potential of polarization-driven refinement for feed-forward Gaussian reconstruction. Unlike image-space normal estimation, Gaussian representations explicitly couple surface orientations with 3D geometry. Importantly, the differentiable mapping from Gaussian parameters through rendered normals to polarization enables physical supervision to propagate directly into the underlying 3D representation. However, unconstrained geometry updates may introduce surface distortions, motivating a geometry-aware refinement strategy that preserves spatial consistency.

In this paper, we propose PGGR-Splat, a polarization-guided test-time geometry refinement framework for feed-forward Gaussian Splatting. Starting from a pretrained RGB reconstruction model, PGGR-Splat refines Gaussian centers and orientations through differentiable polarization rendering, without retraining the backbone. Specifically, spatially shared displacements and bounded rotational updates couple surface normal refinement with actual 3D geometry changes, while polarization consistency and geometry-preserving constraints guide stable optimization.

Our main contributions are summarized as follows:

\begin{enumerate}
    \item We propose PGGR-Splat, a polarization-guided test-time refinement framework that improves feed-forward Gaussian reconstruction without requiring polarimetric
    training data or backbone retraining.

    \item We develop a two-stage refinement strategy that exploits the differentiable Gaussian--normal--polarization mapping to guide input perturbations and constrained Gaussian position and rotation updates.

    \item Experimental results on different multi-view polarization datasets demonstrate that PGGR-Splat achieves more accurate geometric reconstruction than representative RGB feed-forward methods, while maintaining high efficiency compared with per-scene polarization-guided approaches.
\end{enumerate}

\section{Related Works}
\label{sec:formatting}

\subsection{Optimization-based 3D Reconstruction}

Optimization-based 3D reconstruction has achieved remarkable progress in both rendering quality and geometric accuracy. Early neural implicit methods, such as NeRF \cite{mildenhall2021nerf} and NeuS \cite{wang2021neus}, represent scenes using continuous neural fields, but require computationally expensive scene-specific optimization. In recent years, 3D Gaussian Splatting \cite{kerbl20233d} introduced an explicit Gaussian representation that enables high-quality novel view synthesis with real-time rendering. Building upon this framework, 2DGS \cite{huang20242d} further improves geometric accuracy by representing surfaces with oriented planar Gaussian primitives. Later, reflection-aware Gaussian rendering methods \cite{yao2025reflective}\cite{ye20243d}\cite{zhang2026materialrefgs}\cite{zhang2025ref} introduce diffuse-specular decomposition and physical-inspired reflectance modeling to improve glossy scene rendering. 

Despite their impressive reconstruction performance, these methods still rely on iterative optimization for each scene, which  limit their efficiency.

\subsection{Feed-Forward Gaussian Splatting}

To overcome the computational cost of per-scene optimization, recent studies have explored feed-forward Gaussian reconstruction from sparse input views. Early methods, such as pixelSplat \cite{charatan2024pixelsplat} and MVSplat \cite{chen2024mvsplat}, demonstrated the feasibility of directly predicting Gaussian representations from sparse images, inspiring subsequent works that improve reconstruction quality through multi-view geometric cues \cite{liu2024mvsgaussian,xu2025freesplatter}. LaRa \cite{chen2024lara} further introduced Gaussian volumes and group attention for efficient large-baseline reconstruction. DepthSplat \cite{xu2024depthsplat} incorporated pretrained monocular depth priors, while MeshSplat \cite{chang2026meshsplat} leveraged pixel-aligned 2DGS with depth and normal regularization for sparse-view surface reconstruction. Meanwhile, several approaches extended feed-forward reconstruction to unposed images \cite{ye2025no,hong2025pf3plat,kang2025selfsplat}. More recently, G$^3$Splat \cite{hosseinzadeh2025g3splat} introduced geometric consistency constraints to address ambiguities in Gaussian predictions, while ReSplat \cite{xu2026resplat} explored recurrent refinement through rendering feedback.

However, recovering reliable surface geometry remains challenging in reflective and textureless regions, where RGB observations provide insufficient geometric constraints. In contrast, our method exploits complementary polarization cues to directly refine Gaussian geometry at test time, without retraining the feed-forward backbone.

\subsection{Polarization-Guided Vision Tasks}

Polarization imaging provides physical cues related to surface orientation, material properties, and reflection behavior \cite{collett2005field,miyazaki2003polarization,atkinson2017polarisation}. These cues have been widely explored in geometry-related vision tasks, including surface normal estimation \cite{lei2022shape,lyu2023shape, shao2023transparent}, depth estimation \cite{zhu2019depth,blanchon2021p2d,ikemura2024robust,tian2023dps,yu2026cdpr}, and reflection removal\cite{yao2025polarfree}.

Beyond these tasks, polarization has been incorporated into neural scene reconstruction and inverse rendering. Representative methods \cite{baek2018simultaneous}\cite{dave2022pandora}\cite{han2024nersp}\cite{li2024neisf}\cite{shao2024polarimetric}\cite{wu2025glossy}\cite{yang2024gnerp}, exploit polarization constraints to recover surface geometry and material properties. More recently, polarization-guided Gaussian Splatting methods have demonstrated promising reconstruction quality and computational efficiency in challenging scenes. PolGS \cite{han2025polgs} first incorporates polarimetric constraints for reflective surface reconstruction. Later, PolarGuide-GSDR \cite{shan2026polarguide} introduces polarization-guided reflection separation and normal refinement. PhyGaP \cite{wu2026phygap} further develops physically grounded polarization rendering for inverse rendering and relighting, while PolarGS \cite{guo2026polargs} exploits polarization cues to improve photometric consistency and geometric reconstruction.

However, existing polarization-guided scene reconstruction methods generally rely on per-scene optimization. Recently, Poppy \cite{kim2026poppy} demonstrates that polarization observations can refine monocular normal predictions from frozen RGB models through test-time optimization without training with polarimetric data. However, its refinement primarily operates on image-space normal predictions rather than directly optimizing an explicit 3D scene representation. Inspired by this strategy, our method introduces polarization-guided test-time refinement into feed-forward Gaussian Splatting, directly updating constrained Gaussian geometry while preserving the pretrained reconstruction backbone.
\section{Preliminaries}
\label{sec:preliminaries}

\subsection{2D Gaussian Splatting}
\label{sec:prelim_2dgs}

2D Gaussian Splatting(2DGS) represents a scene as a collection of
oriented Gaussian disks in 3D space\cite{huang20242d}.
Each primitive is parameterized by a center
$\boldsymbol{\mu}_i\in\mathbb{R}^3$, a rotation
$\mathbf{R}_i\in SO(3)$, two tangential scales
$(s_i^u,s_i^v)$, opacity $o_i$, and appearance coefficients.
Its surface geometry and normal are defined as
\begin{equation}
\begin{aligned}
    \mathbf{p}_i(u,v)
    &=\boldsymbol{\mu}_i
    +s_i^u u\,\mathbf{R}_i\mathbf{e}_1
    +s_i^v v\,\mathbf{R}_i\mathbf{e}_2,\\
    \mathbf{n}_i&=\mathbf{R}_i\mathbf{e}_3,
\end{aligned}
\label{eq:prelim_surfel}
\end{equation}
where $\mathbf{e}_1,\mathbf{e}_2,\mathbf{e}_3$ denote the
canonical coordinate axes.
Through perspective-correct rasterization and front-to-back
alpha compositing, the rendered camera-space normal is
\begin{equation}
    \hat{\mathbf{n}}(\mathbf{x})
    =\operatorname{normalize}\left(
    \sum_i w_i(\mathbf{x})
    \mathbf{R}_{\mathrm{cw}}\mathbf{n}_i
    \right),
    \label{eq:prelim_rendered_normal}
\end{equation}
where $w_i=a_i\prod_{j<i}(1-a_j)$ is the compositing
weight, $a_i$ denotes the effective opacity, and
$\mathbf{R}_{\mathrm{cw}}$ transforms world-space directions
into the camera frame. This surface-oriented representation
explicitly connects Gaussian geometry with rendered normals.

\subsection{Polarization and Fresnel Reflection}
\label{sec:prelim_polarization}

Linear polarization is characterized by the Stokes vector
$\mathbf{S}=[S_0,S_1,S_2]^\top$, which can be recovered
from four polarization measurements $[I_0, I_{45}, I_{90}, I_{135}]$:
\begin{equation}
\begin{aligned}
    S_0 &= \frac{1}{4}(I_0+I_{45}+I_{90}+I_{135}),\\
    S_1 &= \frac{1}{2}(I_0-I_{90}),\\
    S_2 &= \frac{1}{2}(I_{45}-I_{135}).
\end{aligned}
\label{eq:prelim_stokes}
\end{equation}
Here, $S_0$ denotes the total intensity, while $S_1$
and $S_2$ encode linear polarization.
The polarization magnitude and orientation are further
described by the degree $\rho$ and angle $\phi$ of
linear polarization:

\begin{equation}
    \rho=\frac{\sqrt{S_1^2+S_2^2}}{S_0},
    \quad
    \phi=\frac{1}{2}\operatorname{atan2}(S_2,S_1).
    \label{eq:prelim_dolp_aolp}
\end{equation}

To relate polarization to surface geometry, the
dielectric Fresnel model under unpolarized illumination
is considered~\cite{atkinson2006recovery}.
The diffuse and specular degrees of polarization,
$\rho_d(\theta,\eta)$ and $\rho_s(\theta,\eta)$,
depend on the viewing zenith angle $\theta$ and
refractive index $\eta$.
Here, $\theta$ denotes the angle between the surface
normal and viewing direction.
Under the convention adopted in Poppy~\cite{kim2026poppy},
the diffuse and specular polarization orientations
satisfy $\phi_d=\psi$ and $\phi_s=\psi+\pi/2$,
where $\psi$ is the surface normal azimuth in the
calibrated analyzer frame.

For mixed diffuse and specular reflections, following Poppy
\cite{kim2026poppy}, the specular intensity fraction
is defined as $f=L_s/(L_d+L_s)\in[0,1]$,
where $L_s$ and $L_d$ denote the specular and diffuse
intensities, respectively.
The predicted normalized linear Stokes vector is
then expressed as
\begin{equation}
    \hat{\mathbf{s}}=
    \left[
    (1-f)\rho_d(\theta,\eta)
    -f\rho_s(\theta,\eta)
    \right]
    \begin{bmatrix}
        \cos(2\psi)\\
        \sin(2\psi)
    \end{bmatrix},
    \label{eq:prelim_stokes_prediction}
\end{equation}
where the negative specular term accounts for the
orthogonal polarization orientations.
This formulation establishes the physical relationship
between surface geometry and polarization signals.


\section{Method}
\label{sec:method}

\subsection{Problem Formulation and Overview}
\label{sec:method_overview}

Given two calibrated RGB-polarization observations
$\mathcal{D}=\{\mathbf{I}_v,\mathbf{S}_v,\Pi_v,M_v\}_{v=1}^{2}$,
our goal is to refine a shared Gaussian scene at test time.
Here, $\mathbf{I}_v$ and $\mathbf{S}_v$ denote the RGB image
and linear Stokes vector, respectively,
$\Pi_v=(\mathbf{K}_v,\mathbf{T}_v)$ specifies the camera
parameters, and $M_v$ is the object mask.
A pretrained RGB-based feed-forward backbone
$\mathcal{E}_{\omega}$ generates the initial
Gaussian representation:
\begin{equation}
    \mathcal{G}^{0}
    =\mathcal{E}_{\omega}(\mathbf{I}_1,\mathbf{I}_2),
    \label{eq:method_initialization}
\end{equation}
where $\omega$ denotes the frozen network parameters.

\begin{figure*}
  \centering
  \includegraphics[width=\linewidth]{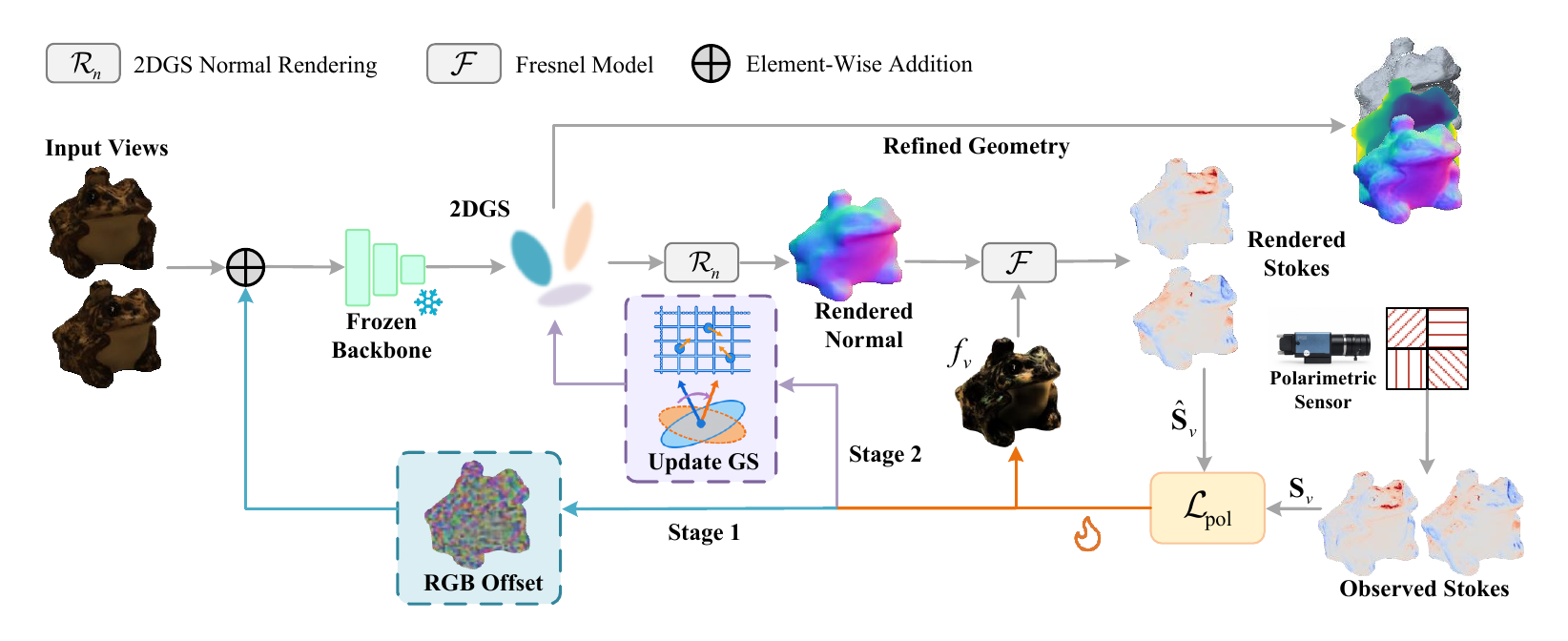}
  \caption{Overview of PGGR-Splat. A frozen RGB backbone initializes a 2DGS scene from two input views. Polarization-guided test-time refinement first optimizes RGB input offsets and then directly updates Gaussian centers and orientations through a shared 3D displacement field and bounded rotations. Differentiable normal rendering and Fresnel-based Stokes prediction enable polarization supervision to refine the underlying 3D geometry while preserving the pretrained backbone.}
  \label{fig:2}
\end{figure*}

As illustrated in Fig.~\ref{fig:2},
PGGR-Splat employs a two-stage test-time refinement strategy.
First, bounded input perturbations guide the frozen network
to improve its geometry predictions. The resulting scene
is then refined through shared 3D displacement fields
and bounded Gaussian rotations. Both stages optimize a
common scene under multi-view polarization supervision,
while Gaussian scales, appearance, opacity, and primitive
membership remain fixed.

\subsection{Polarization-Guided Geometry Supervision}
\label{sec:method_polarization}


Given Gaussian geometry
$\Theta_g=\{\boldsymbol{\mu}_i,\mathbf{q}_i\}_{i=1}^N$
and calibrated view $\Pi_v$, the predicted
polarization is obtained through
\begin{equation}
    \begin{aligned}
        \hat{\mathbf{n}}_v
        &=\mathcal{R}_n(\Theta_g;\Pi_v),\\
        \hat{\mathbf{s}}_v
        &=\mathcal{F}(\hat{\mathbf{n}}_v,f_v;\eta,\Pi_v),
    \end{aligned}
    \label{eq:method_composed_mapping}
\end{equation}
where $\mathcal{R}_n$ denotes differentiable
2DGS normal rendering, $\mathcal{F}$ is the Fresnel
model in Sec.~\ref{sec:prelim_polarization},
and $f_v\in[0,1]$ is a learnable, view-dependent
specular fraction map accounting for mixed reflections.

\paragraph{Polarization consistency.}

We employ Stokes consistency as the primary polarization supervision. The predicted Stokes components use the observed intensity $S_{0,v}$. We minimize the normalized Stokes residual:

\begin{equation}
    \mathcal{L}_{\mathrm{pol}}
    =\frac{1}{V}\sum_{v=1}^{V}
    \left\langle
        \ell_1\!\left(
            \hat{\mathbf{s}}_v-\mathbf{s}_v
        \right)
    \right\rangle_{\Omega_v},
    \label{eq:method_stokes_loss}
\end{equation}
where $V=2$, $\ell_1$ is the Smooth L1 penalty, and $\langle\cdot\rangle_{\Omega_v}$ averages over valid pixels, color channels, and Stokes components.

\paragraph{Auxiliary polarization-direction constraint.}
While Stokes consistency provides the primary
polarization supervision, an auxiliary phase loss
further constrains surface orientation using
observed polarization directions.
Let $\mathbf{d}_v$ denote the normalized observed
Stokes direction and
$\mathbf{h}_v=[\cos(2\psi_v),\sin(2\psi_v)]^\top$
the direction derived from rendered normals.
The auxiliary loss is defined as
\begin{equation}
    \begin{aligned}
        w_v &= \frac{\rho_v^2}{\rho_v^2+\sigma_p^2},\\
        \mathcal{L}_{\mathrm{phase}}
        &=\frac{1}{V}\sum_{v=1}^{V}
        \left\langle
        1-(\mathbf{d}_v^\top\mathbf{h}_v)^2
        \right\rangle_{w_v,\Omega_v}.
    \end{aligned}
    \label{eq:method_phase_loss}
\end{equation}
where $\rho_v$ is the observed DoLP,
$\sigma_p$ controls confidence in weakly polarized
measurements, and
$\langle\cdot\rangle_{w_v,\Omega_v}$
denotes confidence-weighted averaging over valid pixels.
The squared agreement accommodates the orthogonal
diffuse and specular polarization directions.


\subsection{Two-Stage Geometry Refinement}
\label{sec:two_stage}

\paragraph{Differentiable geometry-to-polarization guidance.}

The differentiable mapping in
Eq.~\eqref{eq:method_composed_mapping}
establishes a direct connection between
polarization observations and Gaussian geometry,
allowing polarization supervision to propagate
gradients through rendered surface normals:
\begin{equation}
    \frac{\partial\mathcal{L}_{\mathrm{pol}}}
    {\partial\Theta_g}
    =
    \frac{\partial\mathcal{L}_{\mathrm{pol}}}
    {\partial\hat{\mathbf{s}}}
    \frac{\partial\hat{\mathbf{s}}}
    {\partial\hat{\mathbf{n}}}
    \frac{\partial\hat{\mathbf{n}}}
    {\partial\Theta_g}.
    \label{eq:method_chain_rule}
\end{equation}
Gaussian rotations directly determine primitive
normals, while centers influence rendered normals
through ray--splat intersections and compositing
weights. Consequently, polarization gradients
can refine explicit 3D geometry without introducing
independent normal offsets.

Building on this, PGGR-Splat adopts a two-stage refinement strategy.
The first stage adjusts Gaussian predictions
indirectly through input perturbations and a frozen
RGB backbone, while the second directly optimizes
Gaussian centers and orientations under geometric
constraints.

\paragraph{Input-guided refinement.}
Inspired by Poppy~\cite{kim2026poppy}, we first
introduce bounded RGB input perturbations to refine
Gaussian geometry through a frozen reconstruction
network:
\begin{equation}
    \begin{aligned}
        O_{x,v}
        &=\epsilon_x\,
          \mathcal{U}_x(\tanh P_v),\\
        \mathbf{I}'_v
        &=\mathbf{I}_v+O_{x,v},
    \end{aligned}
    \label{eq:method_input_offset}
\end{equation}
where $P_v$ denotes the learnable low-resolution
offset parameters, $\mathcal{U}_x$ is bilinear
upsampling, and $\epsilon_x$ bounds the perturbation
magnitude. Polarization gradients propagate through
the differentiable renderer and frozen backbone to
optimize $P_v$, indirectly updating Gaussian centers
and rotations while preserving other primitive
attributes.

\paragraph{Gaussian geometry refinement.}
Starting from the input-guided scene
$\overline{\mathcal{G}}$, we directly refine
Gaussian centers and rotations, which determine
surface positions and orientations, respectively.
Other attributes, including scales, opacity, and
appearance, remain fixed to constrain geometry
updates and preserve the initial reconstruction.

To encourage spatial coherence, center corrections
are parameterized by a shared 3D displacement
grid $D$:
\begin{equation}
    \begin{aligned}
        \boldsymbol{\mu}_i
        &=\overline{\boldsymbol{\mu}}_i+\Delta\boldsymbol{\mu}_i,\\
        \Delta\boldsymbol{\mu}_i
        &=r\epsilon_{\mu}\mathcal{B}\left(
        \mathcal{T}(D,\boldsymbol{\xi}_i)
        \right),
    \end{aligned}
    \label{eq:method_center_update}
\end{equation}
where $\mathcal{T}$ denotes trilinear interpolation,
$\boldsymbol{\xi}_i$ is the normalized reference
center, and $r$ is the object scale.
The bounded mapping
$\mathcal{B}(\mathbf{z})=
\tanh(\mathbf{z})/
\max(1,\|\tanh(\mathbf{z})\|_2)$
limits the displacement magnitude to
$r\epsilon_{\mu}$.
The shared field encourages spatially coherent
updates across neighboring Gaussians.

Gaussian rotations are refined through bounded
axis-angle increments:
\begin{equation}
    \begin{aligned}
        \mathbf{q}_i
        &=\Delta\mathbf{q}_i\otimes\overline{\mathbf{q}}_i,\\
        \Delta\mathbf{q}_i
        &=\operatorname{Quat}\left(
        \theta_{\max}\mathcal{B}(\mathbf{a}_i)
        \right),
    \end{aligned}
    \label{eq:method_rotation_update}
\end{equation}
where $\mathbf{a}_i$ is a learnable per-Gaussian
rotation parameter, $\operatorname{Quat}$ converts
axis-angle vectors into quaternions, and
$\theta_{\max}$ bounds the rotation angle.
Both the displacement grid and rotation increments
are zero-initialized.

\begin{figure}[t]
    \centering
    \includegraphics[width=0.5\textwidth]{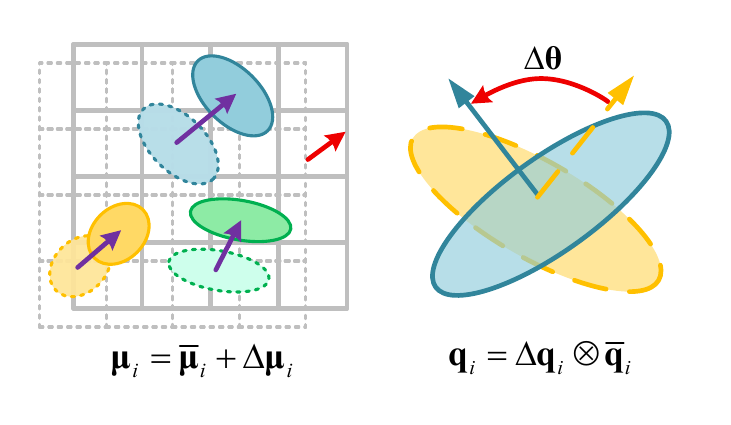}
    \caption{Geometry-constrained Gaussian refinement. \textbf{Left}: A shared 3D displacement field produces spatially coherent Gaussian center updates, illustrated in 2D. \textbf{Right}: Bounded rotation increments directly update Gaussian orientations and their associated surface normals. Dashed and solid primitives indicate the geometry before and after refinement, respectively.}
    \label{fig:method_refinement}
\end{figure}

As shown in Fig.~\ref{fig:method_refinement}, unlike independent image-space normal corrections, these updates directly modify Gaussian geometry, coupling polarization-guided normal refinement with the underlying 3D scene representation.

\subsection{Training Object}

In addition to polarization supervision, we employ standard RGB reconstruction and silhouette losses to preserve appearance and object boundaries. The overall training objective is formulated as
\begin{equation}
    \begin{aligned}
        \mathcal{L}
        ={}&\lambda_p\mathcal{L}_{\mathrm{pol}}
           +\lambda_\phi\mathcal{L}_{\mathrm{phase}}
           +\lambda_I\mathcal{L}_{\mathrm{rgb}}\\
           &+\mathcal{L}_{\mathrm{sil}}
           +\mathcal{R}_{\mathrm{geom}}
           +\lambda_f\operatorname{TV}(f)
           +\mathcal{R}_x,
    \end{aligned}
    \label{eq:method_total_loss}
\end{equation}

where $\mathcal{L}_{\mathrm{rgb}}$ and $\mathcal{L}_{\mathrm{sil}}$ denote masked photometric
and silhouette losses, respectively. $\mathcal{R}_{\mathrm{geom}}$ regularizes Gaussian positions, rotations, and rendered normals, while $\operatorname{TV}(f)$ encourages smooth
reflection mixtures. $\mathcal{R}_x$ constrains input perturbations and is applied only during input-guided refinement. The coefficients $\lambda_p$, $\lambda_\phi$, $\lambda_I$, and $\lambda_f$ control the corresponding loss weights.

\section{Experiment}
\label{sec:experiment}

\subsection{Implementation Details}
\label{sec:Imp_detail}

\paragraph{Training Details}
Our framework is implemented in PyTorch
\cite{paszke2019pytorch} on Ubuntu 22.04 with a single NVIDIA RTX 4090 GPU. At test time, each refinement stage begins with a reflection-mixture warm-up under fixed geometry, followed by joint optimization using Adam. The input-guided result initializes the subsequent Gaussian geometry refinement, where both views jointly supervise the shared scene. When applicable, a separate opacity calibration improves object contours while keeping geometry fixed, with matched settings across comparison methods. Surface meshes are extracted through TSDF fusion of multi-view rendered depth maps, using identical extraction settings across methods.

\paragraph{Datasets}
\label{sec:exp_datasets}

We evaluate PGGR-Splat on three multi-view polarization datasets covering both synthetic and real-world scenes: SMVP3D\cite{han2024nersp}, RMVP3D\cite{han2024nersp}, and NeISF\cite{li2024neisf}. Quantitative evaluation covers nine scenes and 602 held-out views, including four synthetic objects from SMVP3D, three real objects from RMVP3D, and two synthetic scenes from NeISF. Real NeISF scenes are used only for qualitative comparisons due to the absence of ground-truth geometry.

We construct 516 independent two-view reconstruction episodes, with input pairs selected solely based on camera poses. Each episode uses RGB for initialization and polarization for test-time refinement, with disjoint held-out targets. Views sharing the same input pair are evaluated using a common reconstruction, and each available view serves as a target exactly once. For NeISF, the released training and evaluation views are pooled under this protocol. Ground-truth geometry is used exclusively for evaluation.

\paragraph{Baselines}
We compare with RGB-based feed-forward reconstruction methods MVSplat~\cite{chen2024mvsplat}, DepthSplat~\cite{xu2024depthsplat}, G$^3$Splat~\cite{hosseinzadeh2025g3splat} and MeshSplat~\cite{chang2026meshsplat}.
We evaluate our refinement on LaRa~\cite{chen2024lara}, FreeSplatter-O-2DGS~\cite{xu2025freesplatter}, and an object-finetuned MeshSplat\cite{chang2026meshsplat} backbone, using their initial predictions and RGB-only refinement from the same initialization as paired controls. We additionally compare with polarization-based methods PolGS~\cite{han2025polgs} and PhyGaP~\cite{wu2026phygap} in a separate RMVP3D view-count study. These methods use their official implementations with different input views, while our method uses two, with fixed held-out cameras across input-view counts.

\paragraph{Benchmark Metrics}
We evaluate reconstruction quality using relative Chamfer Distance (RCD), normal Mean Angular Error (MAE), and depth Absolute Relative Error (AbsRel). RCD is the bidirectional Chamfer Distance normalized by the complete ground-truth
bounding-box diagonal, reported in units of $10^{-3}$. Normal MAE measures angular errors against ground-truth normals, while AbsRel evaluates depth derived from camera-to-object geometry rather than provided depth maps. Lower values indicate better performance.


\subsection{Comparison with Feed-forward Methods}
\begin{figure*}[t]
    \centering
    \includegraphics[width=\textwidth]{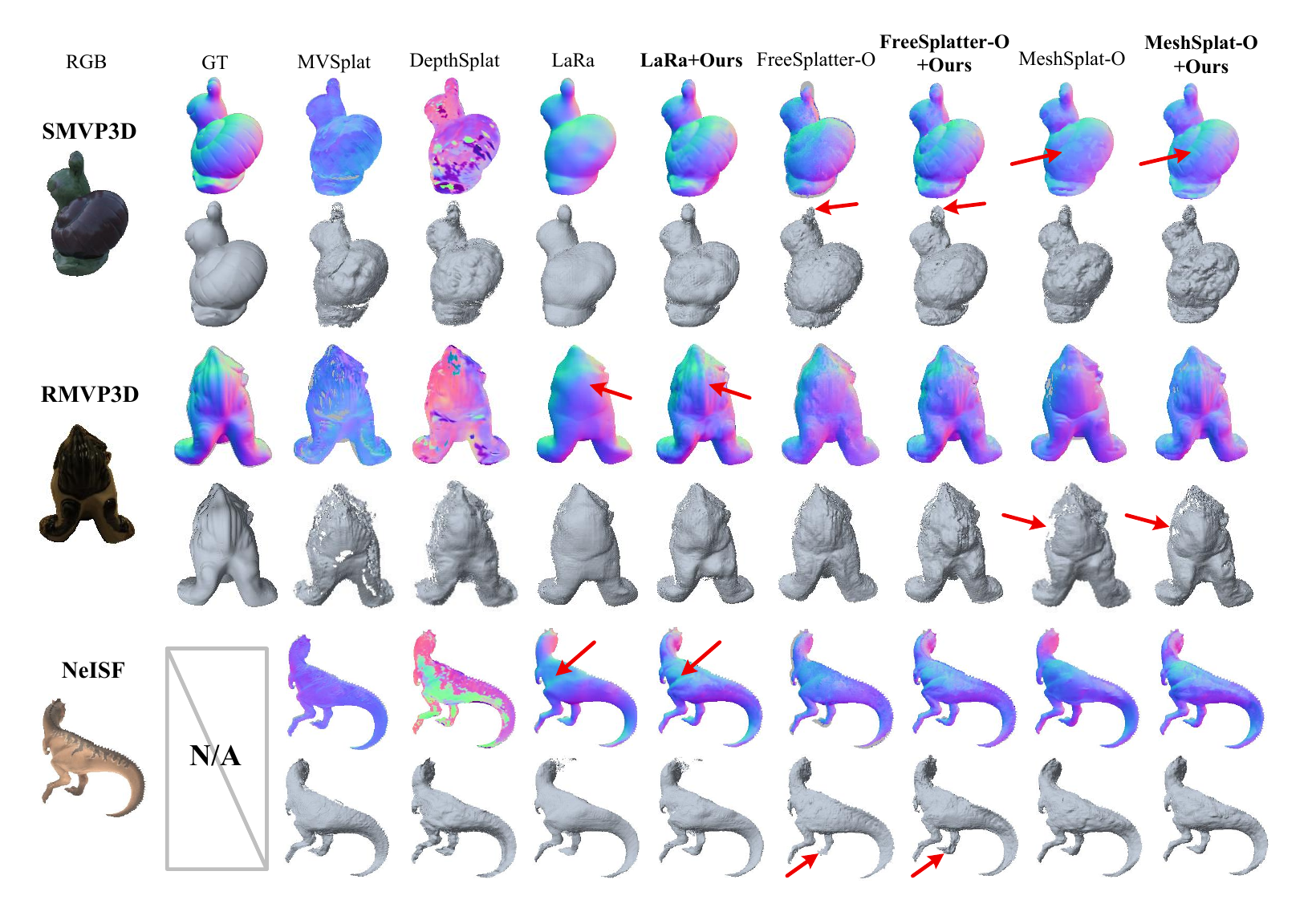}
    \caption{Qualitative comparison of geometric reconstruction on SMVP3D, RMVP3D, and NeISF. For each scene, we present the input RGB image, ground-truth geometry, rendered surface normals, and reconstructed meshes from different feed-forward methods. PGGR-Splat improves surface geometry across different backbones, particularly in challenging regions highlighted by red arrows.}
    \label{fig:compare1}
\end{figure*}

We apply PGGR-Splat to three RGB-based feed-forward Gaussian Splatting backbones and compare the refined reconstructions with representative feed-forward methods. Note that, in addition to publicly available baselines with reliable geometric outputs, we introduce MeshSplat-O, an object-adapted variant fine-tuned on 5,000 Objaverse\cite{deitke2023objaverse} samples using the officially released MeshSplat weights\cite{chang2026meshsplat}. As shown in Fig.~\ref{fig:compare1} and Table~\ref{tab:quantitative_comparison}, our method leverages polarization cues to improve surface geometry reconstruction, particularly in challenging reflective regions.

\begin{table*}[t]
    \centering
    \caption{Quantitative comparison of geometric reconstruction
    on SMVP3D, RMVP3D, and NeISF datasets. NeISF$^{\dagger}$ results are averaged only over synthetic scenes with available ground-truth. Bold values indicate the best performance for each metric. Lower values indicate better performance.}
    \label{tab:quantitative_comparison}
    \setlength{\tabcolsep}{8pt}
    \begin{tabular}{lccccccccc}
        \toprule
        Methods
        & \multicolumn{3}{c}{SMVP3D}
        & \multicolumn{3}{c}{RMVP3D}
        & \multicolumn{3}{c}{NeISF$^{\dagger}$} \\
        \cmidrule(lr){2-4}
        \cmidrule(lr){5-7}
        \cmidrule(lr){8-10}
        & RCD$\downarrow$ & MAE$\downarrow$ & AbsRel$\downarrow$
        & RCD$\downarrow$ & MAE$\downarrow$ & AbsRel$\downarrow$
        & RCD$\downarrow$ & MAE$\downarrow$ & AbsRel$\downarrow$ \\
        \midrule
        MVSplat\cite{chen2024mvsplat}
        & 21.72 & 39.86 & 1.53
        & 37.59 & 38.70 & 2.27
        & -- & 35.89 & -- \\
        DepthSplat\cite{xu2024depthsplat}
        & 74.17 & 59.83 & 5.20
        & 70.46 & 55.21 & 4.76
        & -- & 61.28 & -- \\
        G$^3$Splat\cite{hosseinzadeh2025g3splat}
        & N/A & 36.57 & N/A
        & N/A & 33.46 & N/A
        & -- & 18.71 & -- \\
        MeshSplat\cite{chang2026meshsplat}
        & 23.42 & 29.40 & 1.73
        & 45.08 & 28.41 & 2.91
        & -- & 20.50 & -- \\
        \midrule
        Lara\cite{chen2024lara}
        & 23.52 & 24.11 & 2.32
        & 12.45 & 19.87 & 0.92
        & -- & 26.38 & -- \\
        \textbf{Lara\cite{chen2024lara}+Ours}
        & 20.41 & 19.42 & 2.08
        & \textbf{10.31} & \textbf{16.66} & \textbf{0.74}
        & -- & 22.05 & -- \\
        \midrule
        FreeSplatter-O\cite{xu2025freesplatter}
        & 19.07 & 21.04 & 1.24
        & 20.48 & 21.28 & 1.28
        & -- & 21.36 & -- \\
        \textbf{FreeSplatter-O\cite{xu2025freesplatter}+Ours}
        & \textbf{13.17} & \textbf{17.23} & \textbf{0.93}
        & 14.81 & 18.86 & 1.04
        & -- & 20.12 & -- \\
        \midrule
        MeshSplat-O\cite{chang2026meshsplat}
        & 33.95 & 26.35 & 2.51
        & 17.83 & 21.29 & 1.29
        & -- & 13.56 & -- \\
        \textbf{MeshSplat-O\cite{chang2026meshsplat}+Ours}
        & 23.40 & 24.43 & 1.80
        & 12.82 & 18.12 & 0.93
        & -- & \textbf{10.48} & -- \\
        
        \bottomrule
    \end{tabular}
\end{table*}

\subsection{Comparison with Polarimetric GS Methods}
\begin{figure}[t]
    \centering
    \includegraphics[width=0.5\textwidth]{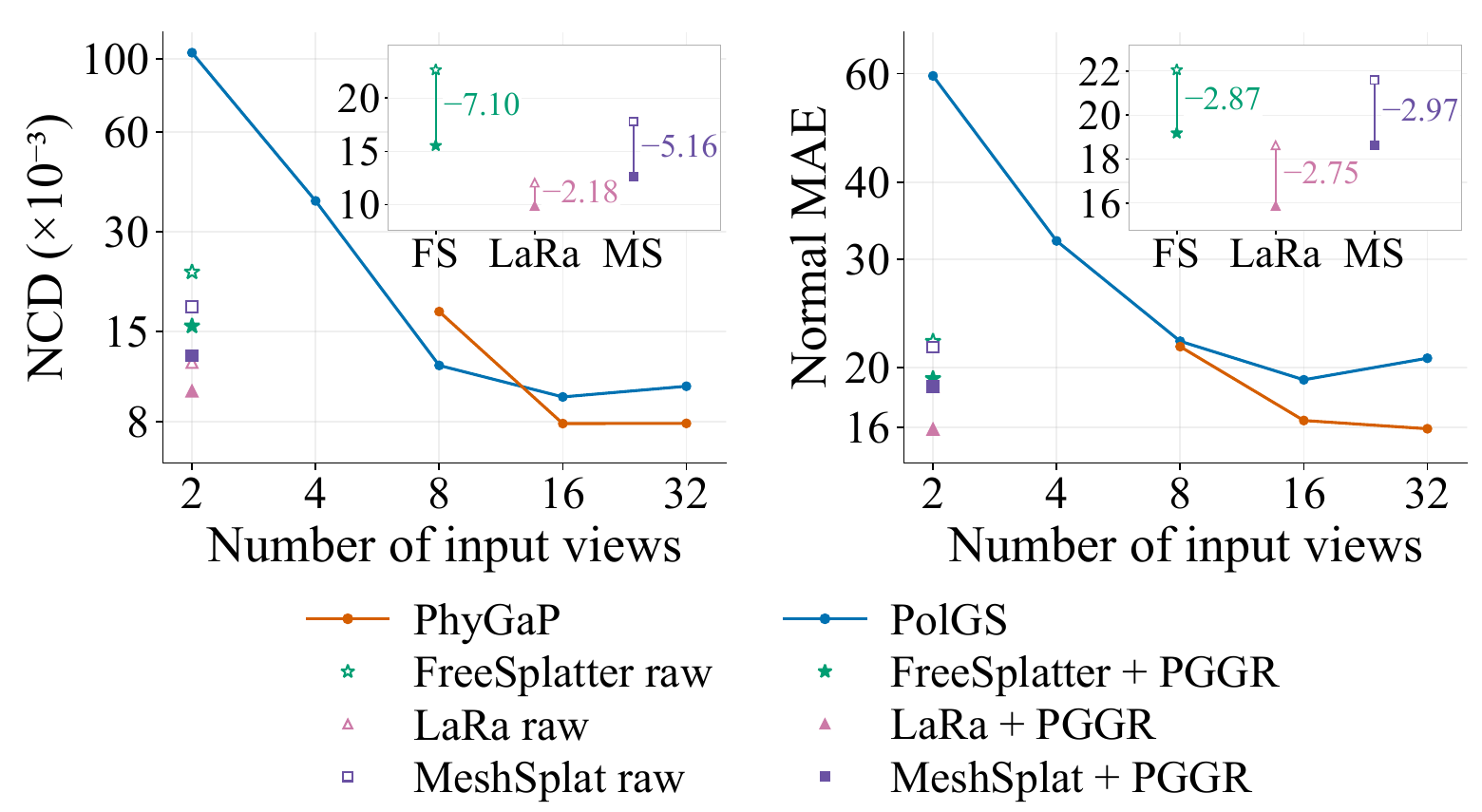}
    \caption{Comparison with polarization-guided Gaussian Splatting methods on RMVP3D. PolGS and PhyGaP are evaluated with 2–32 input views, while PGGR-Splat and its RGB backbones use only two views. PhyGaP fails to produce valid reconstructions under extremely sparse inputs. PGGR-Splat consistently improves NCD and normal MAE across three backbones, demonstrating its effectiveness under sparse-view conditions.}
    \label{fig:compare2}
\end{figure}

\begin{figure}[t]
    \centering
    \includegraphics[width=0.5\textwidth]{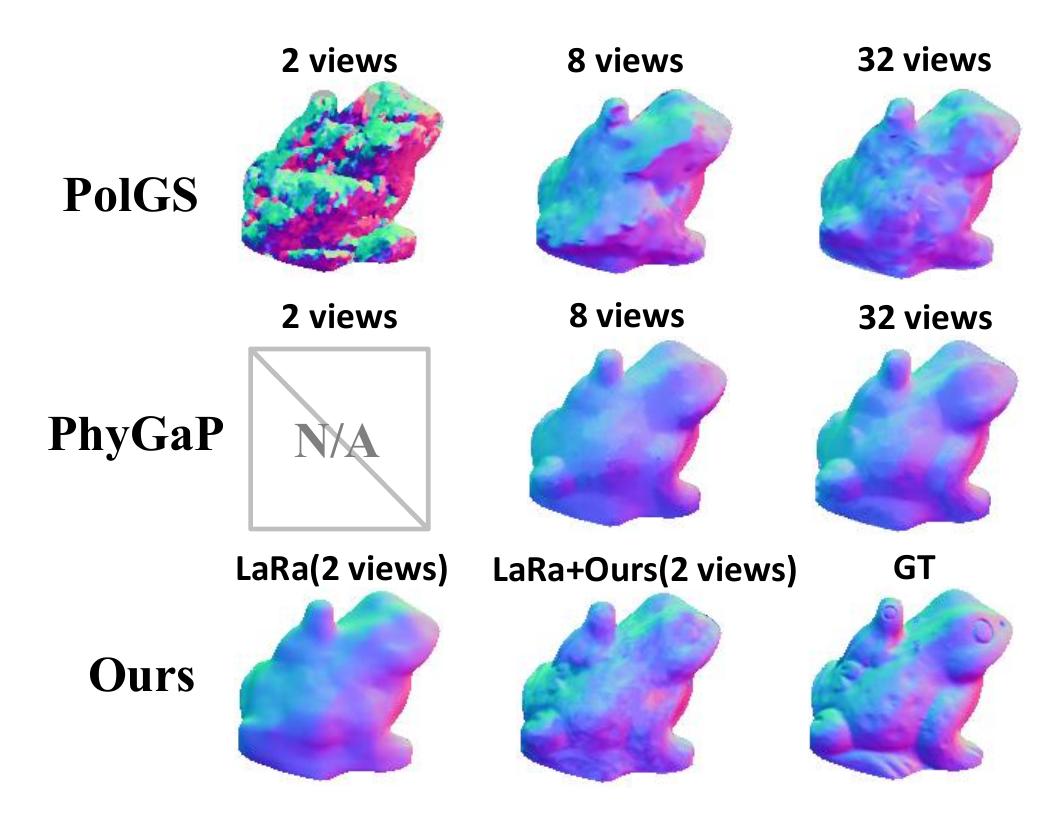}
    \caption{Qualitative comparison of surface normal reconstruction. Polarimetric GS Methods are evaluated with increasing input views, while PGGR-Splat refines RGB backbone outputs with only 2 views. Our method improves surface geometry under sparse-view conditions.}
    \label{fig:compare2_vis}
\end{figure}

Beyond feed-forward baselines, we compare PGGR-Splat with per-scene polarization-guided methods, PolGS \cite{han2025polgs} and PhyGaP \cite{wu2026phygap}, to evaluate reconstruction accuracy and efficiency under sparse observations. On RMVP3D, we construct nine evaluation groups with 18 held-out views. PGGR-Splat uses only two input views, while the competing methods use 2–32 views. As shown in Fig.~\ref{fig:compare2}, PhyGaP fails with 2–4 views, while PolGS suffers substantial geometric degradation under sparse inputs. In contrast, PGGR-Splat consistently improves NCD and normal MAE across three RGB backbones. The qualitative results in Fig.~\ref{fig:compare2_vis} further illustrate these improvements. Moreover, Table~\ref{tab:efficiency} shows that PGGR-Splat requires considerably less reconstruction time than conventional per-scene polarization methods.

\begin{table}[t]
    \centering
    \caption{Comparison of computational efficiency
    with polarization-guided Gaussian Splatting methods.}
    \label{tab:efficiency}
    \setlength{\tabcolsep}{8pt}
    \begin{tabular}{lcc}
        \toprule
        Method & Input views & Time (s) \\
        \midrule
        PolGS                 & 32 & 249.221 \\
        PhyGaP                & 32 & 978.159 \\
        \midrule
        FreeSplatter-O        & 2  & 9.233 \\
        FreeSplatter-O + Ours & 2  & 51.378 \\
        LaRa                 & 2  & 4.555 \\
        LaRa + Ours          & 2  & 30.989 \\
        MeshSplat-O          & 2  & 2.835 \\
        MeshSplat-O + Ours   & 2  & 19.962 \\
        \bottomrule
    \end{tabular}
\end{table}

\subsection{Ablation Study}

\begin{table}[t]
    \centering
    \caption{Ablation study of PGGR-Splat on three datasets.
    Lower values indicate better performance.}
    \label{tab:ablation}
    \footnotesize
    \setlength{\tabcolsep}{5pt}
    \begin{tabular}{lcccccc}
        \toprule
        {Variant}
        & \multicolumn{2}{c}{SMVP3D}
        & \multicolumn{2}{c}{RMVP3D}
        & \multicolumn{2}{c}{NeISF$^{\dagger}$} \\
        \cmidrule(lr){2-3}
        \cmidrule(lr){4-5}
        \cmidrule(lr){6-7}
        & RCD$\downarrow$ & MAE$\downarrow$
        & RCD$\downarrow$ & MAE$\downarrow$
        & RCD$\downarrow$ & MAE$\downarrow$ \\
        \midrule
        w/o Pol
        & 22.01 & 23.67 & 15.04 & 20.78 & -- & 21.49 \\
        w/o $\mathcal{L}_{\mathrm{phase}}$
        & 19.41 & 21.02 & 12.98 & \textbf{17.71} & -- & 18.79 \\
        w/o $O_x$
        & 20.94 & \underline{20.61} & 13.53 & 18.47 & -- & 18.22 \\
        Independent
        & \underline{19.03} & 21.06 & \underline{12.77} & 18.48
        & -- & \underline{18.12} \\
        \textbf{Full}
        & \textbf{18.99} & \textbf{20.36}
        & \textbf{12.65} & \underline{17.88} & -- & \textbf{17.55} \\
        \bottomrule
    \end{tabular}
\end{table}

We conduct ablation experiments on SMVP3D, RMVP3D, and NeISF to evaluate the effectiveness of individual components. As shown in Table~\ref{tab:ablation}, the w/o Pol variant removes polarization losses and input offsets (\(O_x\)), while retaining the same Gaussian geometry parameterization, RGB/silhouette supervision, and regularization. The full model consistently improves geometric reconstruction over this RGB-only variant. Removing the phase loss or $O_x$ generally degrades performance, although the former achieves slightly lower normal MAE on RMVP3D. The Independent variant replaces the shared 3D displacement field introduced in Sec.~\ref{sec:two_stage} with independent per-Gaussian offsets, resulting in less coherent surface geometry and noticeable mesh artifacts. This highlights the importance of spatially constrained geometry refinement.
\section{Conclusion}
We present PGGR-Splat, a polarization-guided test-time refinement framework for feed-forward Gaussian Splatting. Leveraging the differentiable Gaussian–normal–polarization mapping, our two-stage strategy optimizes RGB perturbations through a frozen backbone, followed by constrained Gaussian geometry updates. Experiments on three datasets covering synthetic and real-world scenes demonstrate improved geometric accuracy across feed-forward models, with substantially shorter reconstruction times than conventional per-scene polarization methods. Extending the framework to complex scenes remains a challenge for future work.
\section{LLM Usage Statement}
OpenAI's ChatGPT was used to assist with manuscript organization, language editing, and technical discussions. OpenAI's Codex was used to assist with code implementation, debugging, and inspection. The authors have reviewed and verified all AI-assisted content and take full responsibility for the entire manuscript.
{
    \small
    \bibliographystyle{ieeenat_fullname}
    \bibliography{main}
}

\end{document}